\documentclass[sigconf,nonacm]{acmart}
\setcopyright{none}
\makeatletter
\let\hyxmp@parse@acmart\relax
\let\hyxmp@embed@packet\relax
\g@addto@macro\@titlefont{\fontsize{16.2pt}{20pt}\selectfont}
\g@addto@macro\@authornotes{\footnotetext[1]{\,Corresponding authors.}}
\makeatother
\ifdefined\pdfinfoomitdate\pdfinfoomitdate=1\fi
\ifdefined\pdftrailerid\pdftrailerid{}\fi
\ifdefined\pdfsuppressptexinfo\pdfsuppressptexinfo=15\fi

\usepackage{mathtools,bm}
\usepackage{algorithm}
\usepackage[noend]{algpseudocode}
\usepackage{enumitem}
\usepackage{microtype}
\usepackage{multirow}
\usepackage{colortbl}

\definecolor{BestFill}{HTML}{DCE9F8}
\definecolor{BestInk}{HTML}{073A76}
\definecolor{SecondFill}{HTML}{E2F1EC}
\definecolor{SecondInk}{HTML}{175D50}
\newcommand{\bestvalue}[1]{\textcolor{BestInk}{\underline{\textbf{#1}}}}
\newcommand{\secondvalue}[1]{\textcolor{SecondInk}{#1}}

\newcommand{\R}{\mathbb{R}}
\newcommand{\T}{\mathsf{T}}
\newcommand{\I}{\mathbf{I}}
\newcommand{\diag}{\operatorname{diag}}
\newcommand{\argmin}{\operatorname*{arg\,min}}
\newcommand{\Normal}{\mathcal{N}}
\newcommand{\cset}{\mathcal{C}}
\newcommand{\col}{\operatorname{col}}

\title[The Robot Itself as the Correction Interface]
{The Robot Itself as the Correction Interface:\texorpdfstring{\\}{}
Uncertainty-Aware Motion Redirection from Brief Physical Contact}

\author{Jiurun Song}
\affiliation{\institution{Texas A\&M University}
  \city{College Station}
  \state{Texas}
  \country{United States}}
\email{jiurun\_song@tamu.edu}

\author{Minghui Zheng}
\authornotemark[1]
\orcid{0000-0002-1460-3246}
\affiliation{\institution{Texas A\&M University}
  \city{College Station}
  \state{Texas}
  \country{United States}}
\email{mhzheng@tamu.edu}

\author{Xiao Liang}
\authornotemark[1]
\orcid{0000-0003-4788-8759}
\affiliation{\institution{Texas A\&M University}
  \city{College Station}
  \state{Texas}
  \country{United States}}
\email{xliang@tamu.edu}

\begin{abstract}
During human--robot collaboration, a robot may pursue the correct task objective while
its upcoming local motion becomes inappropriate as local task conditions or the
collaborator's immediate needs change beyond the robot's perception. Physical
interaction provides a direct geometric channel for such local corrections by conveying
the direction and strength of the intended change. Existing physical correction
approaches enable online motion modification, but often rely on sustained guidance or a
prescribed interaction point, constraining when and where a collaborator can intervene.
We present UMBRA, a framework that treats the robot body itself as the correction
interface and enables robot motion redirection through brief physical contact. Using
joint-level proprioception, UMBRA infers the applied correction across candidate
robot-body contact sites, allowing a collaborator to intervene at a reachable body
location in the current robot configuration. UMBRA maintains site-conditioned force
beliefs throughout the interaction and marginalizes them into a probabilistic correction
belief, allowing motion redirection to account for uncertainty in both contact location
and correction force. A convex motion-editing formulation uses this belief to modify the
unexecuted path, with the covariance modulating the response according to directional
uncertainty and geometric constraints ensuring smooth, bounded deformation and forward
progress. The pending edit is updated during contact and retained after release,
allowing a brief physical correction to shape subsequent motion.
We evaluate UMBRA through controlled simulation and real-robot experiments.
UMBRA achieves higher success rates than all four baselines at every simulated
contact budget and in each real-robot scenario. Its pooled real-robot
success rate exceeds that of the strongest baseline by 17.7 percentage
points. On successful real-robot paths, UMBRA requires fewer and shorter
contacts on average, with $0.67$--$0.88\,\mathrm{s}$ per contact across scenarios. Ablation studies
support the role of key design choices, and collaborative disassembly
demonstrations further show the applicability of \mbox{UMBRA} to real-world human--robot
collaboration. Project materials and videos are available at \textcolor[HTML]{003366}{\url{https://9r-song.github.io/umbra/}}.
\end{abstract}



\begin{document}

\begin{teaserfigure}
  \captionsetup{skip=4pt}
  \centering
  \includegraphics[width=\textwidth]{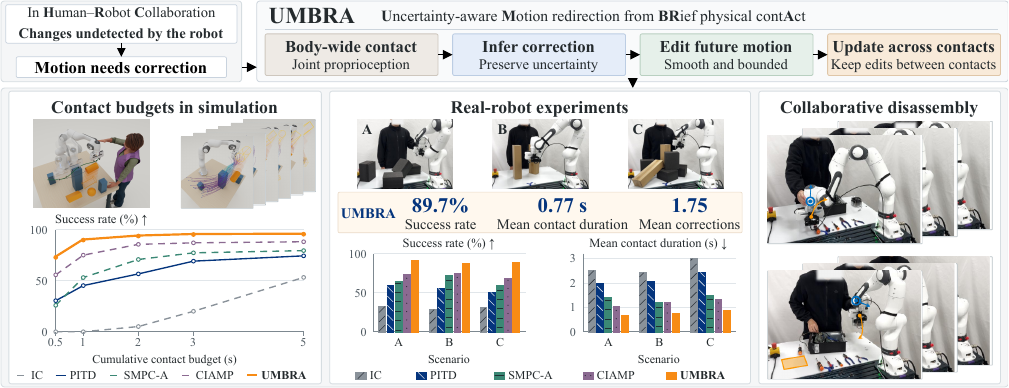}
  \caption{UMBRA overview. Brief robot-body contact redirects future motion
    through proprioceptive inference and uncertainty-aware editing.
    Evaluation covers simulation, real-robot experiments, and
    collaborative disassembly.}
  \Description{Changes undetected by the robot motivate physical motion
    correction. A four-stage workflow connects body-wide contact, correction
    inference, future-motion editing, and updates across contacts. The lower
    panels show simulation scenes and success rates under contact budgets,
    real-robot snapshots and benchmark comparisons, and two sequences of
    collaborative-disassembly snapshots.}
  \label{fig:teaser}
\end{teaserfigure}

\maketitle
\hypersetup{pdfcreator={},pdfproducer={}}

\section{Introduction}
\label{sec:introduction}

In human--robot collaboration, a robot may pursue an appropriate task objective while
its upcoming local motion becomes unsuitable as the environment or the human
collaborator's immediate needs change. Such mismatches can arise when a human
collaborator perceives a local change that is not captured by the robot because of
limited or occluded sensing \cite{ajoudani2018progress}. For example, in collaborative
disassembly \cite{fan2024integrated,liu2023taskconstrained}, a robot may select the
correct tool or component while an unobserved change in object pose or local clearance
makes the nominal transport motion inappropriate. Similar situations also arise in
collaborative assembly \cite{unhelkar2018humanaware} and shared-workspace part delivery
\cite{unhelkar2014comparative}. To support efficient and safe collaboration
\cite{lasota2015analyzing} in such situations, the robot needs a timely and readily
accessible correction modality that allows the human to communicate local motion
adjustments.

Natural language has been used to select high-level robot skills
\cite{ichter2023saycan,singh2023progprompt} and modify manipulation behavior
\cite{cui2023right}, as well as to reshape robot trajectories
\cite{bucker2022reshaping,bucker2023latte} during execution \cite{broad2017realtime}.
Although natural language is well suited to communicating task-level changes and
constraints \cite{tellex2020robots}, it can be less direct for specifying the precise
geometric direction and magnitude of a local motion correction and requires additional
language grounding \cite{paul2018efficient}. Physical interfaces provide a complementary
channel for such motion-level corrections \cite{kalinowska2023embodied}. Through direct
contact with the robot \cite{losey2018trajectory} or a physically operated control
device \cite{hagenow2021corrective}, the human can provide an immediate geometric cue
about how the robot's motion should change.

Physical interaction plays an important role in compliant control
\cite{hogan1985impedance,albu2003cartesian} and cooperative manipulation
\cite{jarrasse2012framework,mortl2012roles}. More recent work has used physical
corrections to modify future trajectories \cite{losey2018trajectory,losey2020correct},
provide intermittent input during autonomous execution \cite{hagenow2021corrective}, and
adapt robot objectives or behavior \cite{bajcsy2017learning,losey2022physical}. Although
these approaches reduce the need for continuous guidance, realizing a correction may
still require sustained or repeated physical input
\cite{lee2011incremental,li2021learning}. Such interventions can increase the collaborator's workload \cite{selvaggio2021autonomy}. We therefore
seek to shorten physical interventions while preserving the information
needed for motion correction. Even a brief push or drag can convey the
intended change through the direction, magnitude, and duration of the
applied force \cite{losey2018review,kalinowska2023embodied}.

Where a collaborator can intervene also matters. Existing methods often
rely on a prescribed interaction point, such as the robot end effector
\cite{losey2018trajectory}, or on a dedicated control device
\cite{hagenow2021corrective}. A collaborator may need to reach for the
designated interface before intervening. Using the robot body itself as
the interface lets the collaborator apply a correction at a link already
within reach. This flexibility introduces an inference challenge.
Different forces applied at different locations can produce similar joint
torques, and a brief contact provides little time to resolve this ambiguity.

In this paper, we present \textbf{UMBRA} (\textbf{U}ncertainty-aware \textbf{M}otion
redirection from \textbf{BR}ief physical cont\textbf{A}ct), a framework that treats the
robot body itself as the correction interface. UMBRA uses joint-level proprioception
to infer the direction and strength of a correction applied at a reachable
link. UMBRA maintains a force belief for each candidate contact site and
combines these beliefs into a correction mean and covariance. The mean guides
the edit of the unexecuted end-effector path, while the covariance limits the
response along uncertain directions. The resulting edit persists after release.
In simulation, we evaluate how accurately UMBRA infers corrections and
how task success varies with the cumulative contact budget. On a real robot,
we compare task success and the number and duration of interventions
across three scenarios (Fig.~\ref{fig:teaser}). The main contributions can be summarized as follows:

\begin{itemize}[leftmargin=*,label=\textbullet,itemsep=2pt,topsep=3pt]

  \item \textbf{A body-wide physical correction interface with proprioceptive
          correction inference.}
        We develop a joint-torque inference scheme that accounts for
        contact-location-dependent responses and marginalizes contact-site ambiguity
        when estimating the applied correction, enabling brief corrections across the
        robot body without a prescribed interaction point.

  \item \textbf{An uncertainty-shaped convex formulation for motion redirection
          from brief physical corrections.}
        We formulate convex motion-editing problems over candidate support lengths
        that convert the inferred correction into smooth, bounded edits of
        the unexecuted end-effector path. The inferred correction drives the redirection,
        while its uncertainty modulates the response under deformation and
        forward-progress constraints.

\end{itemize}

\section{Related Work}
\label{sec:related}
\subsection{Physical Interaction for Motion Correction}

Physical human--robot interaction (pHRI) has long supported compliant control and
physical guidance \cite{deSantis2008atlas,haddadin2016physical,hogan1985impedance,
albu2003cartesian}, as well as cooperative manipulation
\cite{jarrasse2012framework,mortl2012roles}. More recent work uses physical input to
modify planned motion during execution. Physically interactive trajectory deformation
modifies future motion using measured interaction forces \cite{losey2018trajectory},
while corrective shared autonomy incorporates intermittent corrections during autonomous
execution \cite{hagenow2021corrective}. However, these approaches often rely on
prescribed interaction points or dedicated devices
\cite{losey2018trajectory,hagenow2021corrective}, limiting where corrections can be
delivered.

Proprioceptive sensing supports collision detection and isolation using momentum
observers \cite{haddadin2017collisions} and surface contact localization using a
particle filter \cite{manuelli2016localizing}. Features of the contact dynamics can
also distinguish collisions from deliberate physical interaction \cite{golz2015contact}.
Recent contact-informed adaptive motion planning extends physical correction
to robot-body contact by estimating contact location and force for online motion
adaptation \cite{song2026adaptive}. While this broadens where corrections can be
applied, brief contact often provides limited evidence, making point estimates of
contact location and force sensitive to contact ambiguity. UMBRA instead treats
the robot body as an uncertainty-aware correction interface, preserving
correction uncertainty when generating robot motion edits. This allows
the robot to respond to brief physical input without prematurely
committing to a single interpretation of the correction.

\begin{figure*}[t]
  \centering
  \includegraphics[width=\textwidth,trim={0bp 2bp 0bp 2bp},clip]{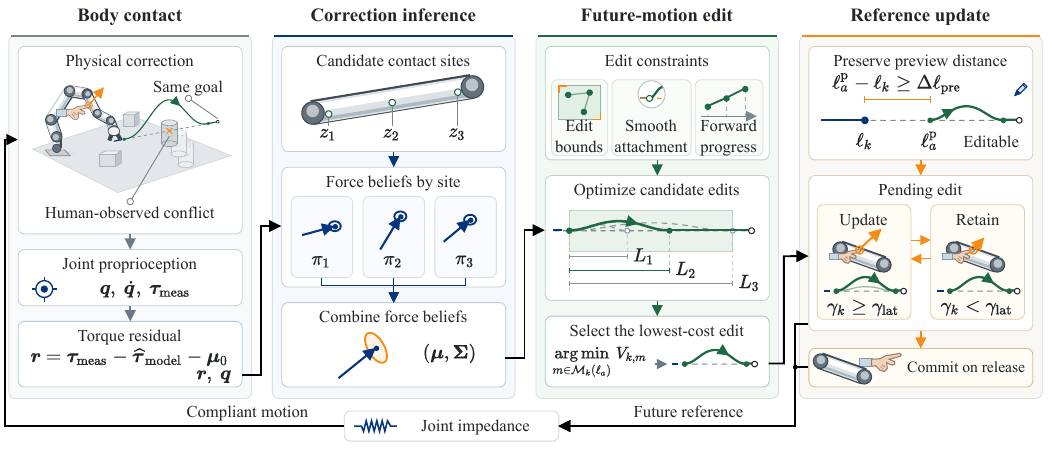}
  \caption{Overview of the UMBRA framework. Joint-level proprioception yields a
    correction belief that guides uncertainty-shaped edits of robot
    motion.}
  \Description{A four-module diagram connects body contact, proprioceptive
    correction inference, future-motion editing, and reference updating.
    Site-conditioned force beliefs are marginalized to guide constrained
    path edits. The pending edit is updated or retained according to contact
    evidence and committed upon release. A joint impedance controller
    tracks the resulting reference and provides compliant motion.}
  \label{fig:method}
\end{figure*}

\subsection{Physical Interaction for Objective Inference}

Physical interaction has also been treated as an information source for inferring latent
task intent. Physical corrections have been used to infer objective-function parameters
\cite{bajcsy2017learning,jin2023directional} and identify task-relevant features for
incremental adaptation \cite{bajcsy2018feature}. Online and sequential corrections
further support learning desired trajectories, goals, and broader human objectives
\cite{losey2020correct,li2021learning}, while unified formulations combine corrections
with demonstrations and preferences \cite{mehta2024unified}. Directional feedback has
also been incorporated into model-predictive control for safety-constraint inference
\cite{xie2026safe}, and pHRI has been framed more broadly as a communication process
through which human corrections convey task-relevant information
\cite{losey2022physical}. A central issue in interpreting such feedback is that a
physical correction may admit multiple plausible explanations. Prior work has therefore
modeled uncertainty over inferred preferences for active learning and risk-sensitive
robot behavior \cite{losey2018uncertainty}, while incomplete feature or objective
representations have motivated methods for reasoning about model misspecification
\cite{bobu2018misspecified,bobu2020misspecification,bobu2021featureexpansive}. Although
these studies primarily address latent objective inference, they establish the
importance of retaining uncertainty when interpreting physical corrections. UMBRA
applies this principle to local motion redirection, where brief contact provides limited
evidence and contact-site ambiguity directly affects the inferred correction.

\section{Method Introduction}
\label{sec:problem}

Consider an $n$-DoF torque-sensed manipulator executing a Cartesian end-effector
reference path $\bm x^{\mathrm{ref}}(\ell)\in\R^3$, parameterized by arc length
$\ell\in[0,\ell_{\mathrm f}]$. The high-level task objective and terminal goal remain
fixed, while a local unexecuted portion of the path may require correction as task
conditions change. At update cycle $k$, a human collaborator applies a resultant force
$\bm F_k\in\R^3$ at an unknown body location $z_k$ in the modeled contact set
$\mathcal S$. The contact site determines where the collaborator intervenes.
Force direction specifies how to redirect the end-effector path.
Force magnitude conveys correction strength, and the motion editor
determines the displacement.
Both force and location may vary during contact. A contact episode begins at detected onset
and ends at release, with no prescribed interaction duration.

Let $\mathcal D_{1:k}$
denote the proprioceptive observations collected during the current episode. UMBRA
uses these observations to maintain a joint belief $\beta_k(\bm F,z)$
over the applied force and contact location. For motion generation, UMBRA
summarizes this belief by its marginal mean $\bm\mu_k\in\R^3$ and covariance
$\bm\Sigma_k\in\R^{3\times3}$. The mean represents the inferred correction, while the
covariance retains directional uncertainty associated with sensing, model uncertainty,
and contact-location ambiguity. The motion stage uses $(\bm\mu_k,\bm\Sigma_k)$ to produce a bounded edit of
the unexecuted path. Figure~\ref{fig:method} summarizes the overall
architecture.

\section{Proprioceptive Inference of Physical Corrections}
\label{sec:inference}

\subsection{Proprioceptive Observation and Site-Conditioned Belief}
\label{sec:residual}

The inference stage converts joint-level proprioceptive measurements into a belief over
both the applied correction and its robot-body location. The modeled robot surface is
partitioned into $N_s$ cells represented by candidate contact sites $z_j$,
$j=1,\ldots,N_s$. Let $\bm\tau_{\mathrm{meas},k}\in\R^n$ denote the measured joint
torque, $\widehat{\bm\tau}_{\mathrm{model},k}\in\R^n$ the modeled inertial, Coriolis,
gravity, friction, and payload torques, and $\bm\mu_0\in\R^n$ the mean no-contact
residual. For candidate site $z_j$, let $\bm q_k\in\R^n$ denote the joint
configuration, $\bm J_{z_j}(\bm q_k)\in\R^{3\times n}$ the translational Jacobian, and
$\bm C_{j,k}:=\bm J_{z_j}(\bm q_k)^{\T}\in\R^{n\times3}$. Under the site hypothesis
$z_j$, the centered joint-torque residual is modeled as
\begin{equation}
  \bm r_k
  :=
  \bm\tau_{\mathrm{meas},k}
  -\widehat{\bm\tau}_{\mathrm{model},k}
  -\bm\mu_0
  =
  \bm C_{j,k}\bm F_k+\bm\epsilon_k,
  \qquad
  \bm\epsilon_k\sim\Normal(\bm0,\bm R_k),
  \label{eq:siteobservation}
\end{equation}
where $\bm R_k\in\R^{n\times n}$ is a positive-definite covariance matrix
representing uncertainty in the joint-torque observation model. Contact evidence is measured by the Mahalanobis energy
$\gamma_k=\bm r_k^{\T}\bm R_k^{-1}\bm r_k$. Hysteretic thresholds identify contact
onset and release, while a latch threshold $\gamma_{\mathrm{lat}}$ identifies samples
used to update the correction belief and pending motion edit.

The applied correction and contact location may both evolve during physical interaction,
so UMBRA represents them dynamically. The force follows a first-order Gauss--Markov process, while the contact
site follows a local Markov transition over neighboring surface cells. An interacting
multiple-model (IMM) filter~\cite{blom1988imm} maintains a site probability $\pi_{j,k}$ and a conditional
Gaussian force belief $\Normal(\bm\mu_{j,k},\bm P_{j,k})$ for each candidate site.
Standard IMM prediction and measurement updates propagate the site-conditioned
correction beliefs as the interaction evolves.

\subsection{Marginal Correction Belief}

UMBRA can redirect motion without identifying a unique contact site.
Marginalizing the site-conditioned force beliefs gives the Cartesian
correction mean and covariance
\begin{align}
  \bm\mu_k
   & =
  \sum_{j=1}^{N_s}
  \pi_{j,k}\bm\mu_{j,k},
  \label{eq:marginalmean}
  \\
  \bm\Sigma_k
   & =
  \sum_{j=1}^{N_s}
  \pi_{j,k}
  \left[
    \bm P_{j,k}
    +
    (\bm\mu_{j,k}-\bm\mu_k)
    (\bm\mu_{j,k}-\bm\mu_k)^{\T}
    \right].
  \label{eq:marginalcov}
\end{align}
The first contribution to $\bm\Sigma_k$ represents force uncertainty conditioned on
individual contact sites, while the second represents disagreement among the
site-conditioned correction estimates. When plausible sites imply similar forces,
their disagreement contributes little to the covariance, even if the contact
location remains uncertain.

\section{Uncertainty-Shaped Future-Motion Redirection}
\label{sec:redirection}

\subsection{Bounded Future-Motion Edit}

The motion stage converts the probabilistic correction belief into a smooth local
edit of an unexecuted interval of the reference path. For a new edit, the algorithm
considers an ordered set of candidate support lengths
$\mathcal L_{\mathrm{edit}}=\{L_1,\ldots,L_M\}$. Candidate $m$ acts over
$\mathcal I_m=[\ell_a,\ell_a+L_m]$, where all candidates share the edit start $\ell_a$.
The anchor path $\bm x_a(\ell)$ and total edit state $\bm w^0\in\R^9$ are fixed at
contact onset. A newly allocated interval uses $\bm w^0=\bm0$, while an updateable
interval retains its existing edit state. Let
$\bm E=[\bm e_1,\bm e_2,\bm e_3]\in\mathrm{SO}(3)$ denote a local frame at $\ell_a$,
with $\bm e_1$ aligned with the path tangent, and let
$\bm D=\diag(d_1^{\max},d_2^{\max},d_3^{\max})\succ0$ encode directional deformation
limits. For normalized coordinate $\xi_m=(\ell-\ell_a)/L_m$, the candidate deformation
is
\begin{equation}
  \delta\bm x_m(\ell;\bm w)
  =
  \bm E\bm D\bm\Phi(\xi_m)\bm w,
  \label{eq:bezieredit}
\end{equation}
where
$\bm\Phi(\xi) = [\,b_3^8(\xi)\I_3\;\; b_4^8(\xi)\I_3\;\; b_5^8(\xi)\I_3\,] \in\R^{3\times9}$,
$\I_3$ is the $3\times3$ identity matrix, $b_j^8$ is a degree-eight Bernstein basis
function, and $\bm w=\col(\bm p_3,\bm p_4,\bm p_5)\in\R^9$ stacks the free control-point
coordinates. Fixed boundary control points make the deformation and its first two
arc-length derivatives vanish at both ends of $\mathcal I_m$, yielding $C^2$ attachment
to a $C^2$ anchor path \cite{farouki2012bernstein}. The admissible set $\cset_m$
combines normalized bounds on the free control points with linear derivative constraints
that preserve forward progress along the local path tangent. Together with the
directional scaling in $\bm D$, these constraints bound the spatial extent of the edit. Because
the constraints apply to the total edit state, an updateable interval remains bounded
under subsequent physical corrections.

\begin{algorithm}[t]
  \caption{Online correction inference and motion editing}
  \label{alg:umbra}
  \begin{algorithmic}[1]
    \Require Reference path $\bm x^{\mathrm{ref}}$ and modeled contact set
    $\mathcal S$

    \State Detect contact onset, reuse or allocate a feasible future interval,
    and store $\bm x_a$ and $\bm w^0$
    \State Initialize site-conditioned correction beliefs

    \While{release has not been confirmed}
    \State Compute residual $\bm r_k$ and contact evidence $\gamma_k$
    \If{$\gamma_k\ge\gamma_{\mathrm{lat}}$}
    \State Propagate and update site-conditioned beliefs
    \State Compute $(\bm\mu_k,\bm\Sigma_k)$ using
    \eqref{eq:marginalmean}--\eqref{eq:marginalcov}
    \State Solve \eqref{eq:candidateqp} for each feasible support
    \State Reject edits that collide with known obstacles
    \If{a candidate remains}
    \State Select $m_k^\star$ and publish \eqref{eq:onlinereference}
    \State Store the belief and selected edit
    \EndIf
    \Else
    \State Retain the belief and edit, and test for release
    \EndIf
    \State Limit path progression to preserve the required preview
    \EndWhile

    \State Commit the latest informative candidate if available, or retain the
    current reference otherwise
    \State Release unused reservations and lock non-updateable intervals

  \end{algorithmic}
\end{algorithm}

\subsection{Correction-Belief-Driven Motion Redirection}

The optimization translates the marginal correction belief into a path edit. The
correction mean determines the preferred direction and strength of the edit, while the
covariance regulates the response according to directional confidence. Let
$\Delta\bm w:=\bm w-\bm w^0$ denote the change from the edit state stored at contact
onset. Fixed normalizing scales $F_0>0$ and $d_0>0$ define
$\widetilde{\bm\mu}_k:=\bm\mu_k/F_0$ and $\widetilde{\bm\Sigma}_k:=\bm\Sigma_k/F_0^2$.
Let $\bm B=[\,\I_3\;\I_3\;\I_3\,]$ and
$\bm G=(9d_0)^{-1}\bm E\bm D\bm B\in\R^{3\times9}$. The map $\bm G$ converts a change
in the Bézier control points into the normalized support-average Cartesian edit,
providing a common Cartesian representation in which the correction mean and covariance
shape motion generation.

Path deformation is regularized over the complete candidate support. Let
$\bm H_0,\bm H_2\in\R^{9\times9}$ denote the displacement and curvature Gram matrices of
the normalized Bézier deformation, computed over the normalized support with directional
scaling $\bm D/d_0$. Their dependence on physical support length is captured by
\begin{equation}
  \bm H(L_m)
  =
  \alpha_0\frac{L_m}{L_0}\bm H_0
  +
  \alpha_2
  \left(\frac{L_0}{L_m}\right)^3
  \bm H_2,
  \label{eq:edithessian}
\end{equation}
where $L_0>0$ is a reference length, $\alpha_0>0$ weights displacement, and
$\alpha_2\ge0$ weights curvature. For a fixed normalized deformation, longer
supports increase the displacement cost, while shorter supports increase
the curvature cost. For each candidate support $m$, UMBRA solves
\begin{equation}
  \begin{aligned}
    \bm w_{k,m}^{\star}
    =
    \argmin_{\bm w\in\cset_m}\quad
     &
    \frac{1}{2}
    \Delta\bm w^{\T}
    \bm H(L_m)
    \Delta\bm w
    -
    \widetilde{\bm\mu}_k^{\T}
    \bm G\Delta\bm w
    \\
     &
    +
    \frac{\rho}{2}
    \Delta\bm w^{\T}
    \bm G^{\T}
    \widetilde{\bm\Sigma}_k
    \bm G
    \Delta\bm w ,
  \end{aligned}
  \label{eq:candidateqp}
\end{equation}
where $\rho\ge0$ controls the influence of correction uncertainty. The first term
regularizes path deformation, the second aligns the edit with the inferred correction,
and the third increases resistance along directions with higher correction uncertainty.
The admissible set $\cset_m$ enforces the geometric properties described above. Since
$\bm H(L_m)$ is positive definite and the covariance contribution is positive
semidefinite, each feasible candidate problem is a convex quadratic program with a unique
solution. Let $V_{k,m}$ denote the optimal objective value and
$\mathcal M_k(\ell_a)$ the indices of feasible candidates that pass the
collision check in Sec.~\ref{sec:onlineupdate}. If any remain, UMBRA selects the index
$m_k^\star$ with the lowest $V_{k,m}$. The edit length thus
depends on the correction belief, geometric constraints, and available path.

\begin{figure}[t]
  \centering
  \includegraphics[width=\columnwidth]{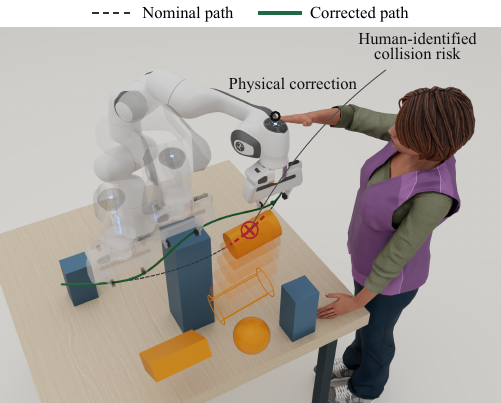}
  \caption{Simulation scenario for motion redirection under a brief simulated
    physical correction.}
  \Description{An external force correction is applied to the robot arm
    before the nominal motion encounters a displaced obstacle. The gray dashed
    nominal path intersects the cylinder, while the dark-green corrected path
    bypasses it.}
  \label{fig:simulation-redirection}
\end{figure}

\subsection{Online Reference Update}
\label{sec:onlineupdate}

UMBRA edits only unexecuted motion and maintains a preview margin between the current
path coordinate $\ell_k$ and any updateable interval, allowing online inference and
optimization to complete before the edited motion is reached. Let
$\ell_a^{\mathrm p}$ denote the start of a pending interval and
$\Delta\ell_{\mathrm{pre}}>0$ the required preview distance. An existing pending
interval is reused while $\ell_a^{\mathrm p}-\ell_k\ge\Delta\ell_{\mathrm{pre}}$.
Otherwise, UMBRA allocates the
earliest feasible future interval that fits within the remaining path and avoids locked
or reserved intervals. Path progression is limited when needed to preserve the preview.

A low-level joint impedance controller provides compliance during contact.
Excessive contact force stops the robot. At each informative proprioceptive
sample, UMBRA updates the correction belief, computes
$(\bm\mu_k,\bm\Sigma_k)$, and solves \eqref{eq:candidateqp} for each feasible
support. Before selecting $m_k^\star$, UMBRA checks each candidate edit against
the obstacle geometry known to the nominal planner. The resulting pending
reference is
\begin{equation}
  \bm x_k^{\mathrm{cand}}(\ell)
  =
  \begin{cases}
    \bm x_a(\ell)
    +
    \delta\bm x_{m_k^\star}
    (\ell;\bm w_{k,m_k^\star}^{\star}),
     &
    \ell\in\mathcal I_{m_k^\star},
    \\
    \bm x_a(\ell),
     &
    \text{otherwise}.
  \end{cases}
  \label{eq:onlinereference}
\end{equation}
All updates within a contact episode are computed relative to the fixed state $\bm w^0$,
so sustained contact refines a single pending edit without repeatedly accumulating the
same correction.

\begin{figure}[t]
  \centering
  \includegraphics[width=\columnwidth]{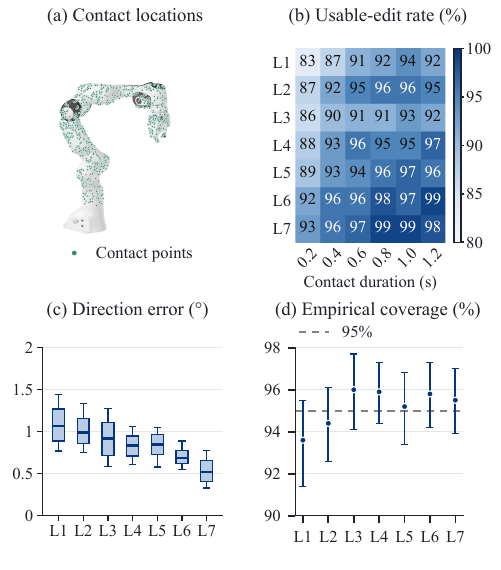}
  \caption{Body-wide correction inference in simulation across robot links and
    contact durations: (a) sampled surface contact locations, (b)
    usable-edit rate, (c) force-direction error, and (d) empirical
    coverage of the nominal 95\% uncertainty region.}
  \Description{Contact locations on the robot surface, a link-by-duration
    usable-edit heatmap, link-wise direction-error box plots, and empirical
    coverage intervals relative to a nominal 95 percent level.}
  \label{fig:sim-perception}
\end{figure}

\begin{figure*}[t]
  \centering
  \includegraphics[width=0.96\textwidth]{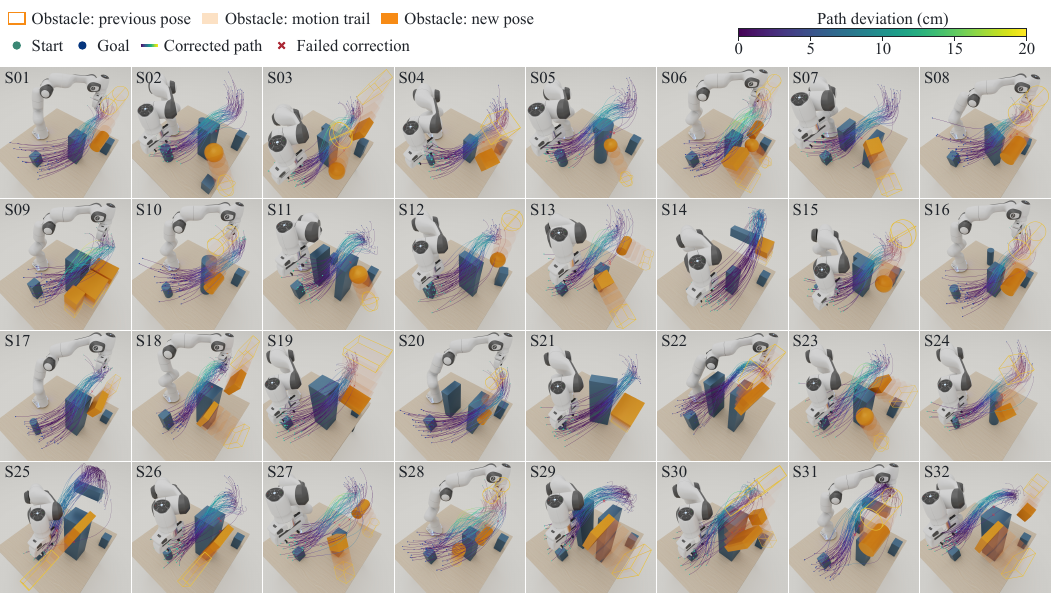}
  \caption{Simulated UMBRA motion redirection after obstacle relocation under a
    $5\,\mathrm{s}$ cumulative contact budget.}
  \Description{Thirty-two tabletop scenes arranged in four rows and eight
    columns, showing relocated obstacles and color-coded corrected
    trajectories. Failed corrections are marked by red crosses.}
  \label{fig:sim-scenes}
\end{figure*}

\begin{figure}[t]
  \centering
  \includegraphics[width=0.89\columnwidth]{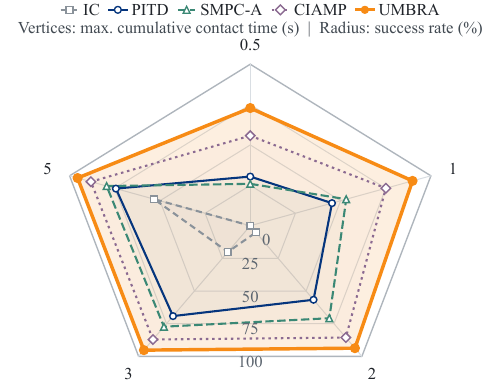}
  \caption{Motion-redirection benchmark in simulation across cumulative
    contact budgets.}
  \Description{A five-axis radar plot comparing the success rates of IC,
    PITD, SMPC-A, CIAMP, and UMBRA under cumulative contact budgets of
    0.5, 1, 2, 3, and 5 seconds. UMBRA achieves the highest success rate at
    each budget.}
  \label{fig:sim-budget-benchmark}
\end{figure}

When contact evidence falls below $\gamma_{\mathrm{lat}}$, UMBRA retains the latest
informative candidate while testing for release. If informative evidence returns, the
stored beliefs are propagated and online updating resumes. Once release is confirmed,
the retained candidate is committed to the future reference. A later correction may
continue updating the same interval while sufficient preview remains. Otherwise, the
interval is locked and subsequent corrections are placed farther along the unexecuted
path. UMBRA treats detected contacts as corrections, so an accidental touch can
trigger a bounded edit.
Algorithm~\ref{alg:umbra} summarizes the online procedure.

\begin{figure}[t]
  \centering
  \includegraphics[width=0.91\columnwidth]{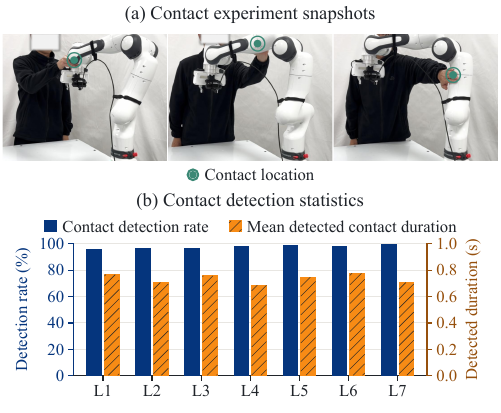}
  \caption{Body-wide contact detection experiments: (a) representative
    snapshots and (b) detection rate (left axis) and mean detected
    contact duration (right axis).}
  \Description{Contact experiment snapshots above a dual-axis grouped bar
    chart reporting detection rates and detected durations for links L1--L7.}
  \label{fig:hardware-perception}
\end{figure}

\section{Evaluation}
\label{sec:evaluation}

We evaluate UMBRA in simulation and real-robot experiments on
correction inference and motion redirection, including baseline
comparisons and component ablations, and further demonstrate it
in real-world collaborative disassembly tasks.
For contact inference, UMBRA uses
onset, release, and latch thresholds of $30$, $18$, and $24$, respectively.
For motion editing, we use an uncertainty weight of $\rho=4$,
directional deformation limits
$\bm D=\diag(0.10,0.40,0.40)\,\mathrm{m}$, and a preview distance
of $\Delta\ell_{\mathrm{pre}}=0.05\,\mathrm{m}$.

\subsection{Simulation}
\label{sec:simulation}

Simulations are conducted in Isaac Sim 4.5 with collision-free nominal trajectories
generated by cuRobo. Joint measurements are obtained from Isaac Sim, while modeled joint
torques and contact-point Jacobians are computed using Pinocchio. Physical corrections
are simulated as intermittent external forces applied at robot-body locations.
UMBRA has no access to the ground-truth forces or contact locations
used to evaluate its estimates.
Figure~\ref{fig:simulation-redirection} shows a representative
UMBRA motion redirection after obstacle relocation.

\subsubsection{Body-Wide Correction Inference}
\label{sec:sim-inference}

We evaluate force-direction accuracy and uncertainty coverage for
contacts on links L1--L7 lasting $0.2$--$1.2\,\mathrm{s}$ in
$0.2\,\mathrm{s}$ increments (100 trials per link--duration condition,
4,200 in total). For L1, we restrict forces to the horizontal plane
because the first joint's torque residual is insensitive to forces along
its vertical axis. We add Gaussian noise to simulated joint torques
before inference. A usable edit shifts the end-effector path
in the intended direction and meets a minimum displacement threshold.
Usable-edit rates range from 83\% to 93\% across links at $0.2\,\mathrm{s}$
(Fig.~\ref{fig:sim-perception}). Pooled rates reach 94.3\% at
$0.6\,\mathrm{s}$ and 95.3--95.9\% at $0.8$--$1.2\,\mathrm{s}$.
Median force-direction errors range from $0.52^{\circ}$ to $1.07^{\circ}$
across links. In Fig.~\ref{fig:sim-perception}c, boxes show interquartile ranges, with whiskers extending
to the outermost observations within the 10th--90th percentiles.
Mean temporal coverage across trials ranges from 93.6\% to 96.0\%
by link. All 95\% confidence intervals obtained by bootstrapping
trials include the nominal 95\% level.

\begin{figure}[t]
  \centering
  \includegraphics[width=\columnwidth]{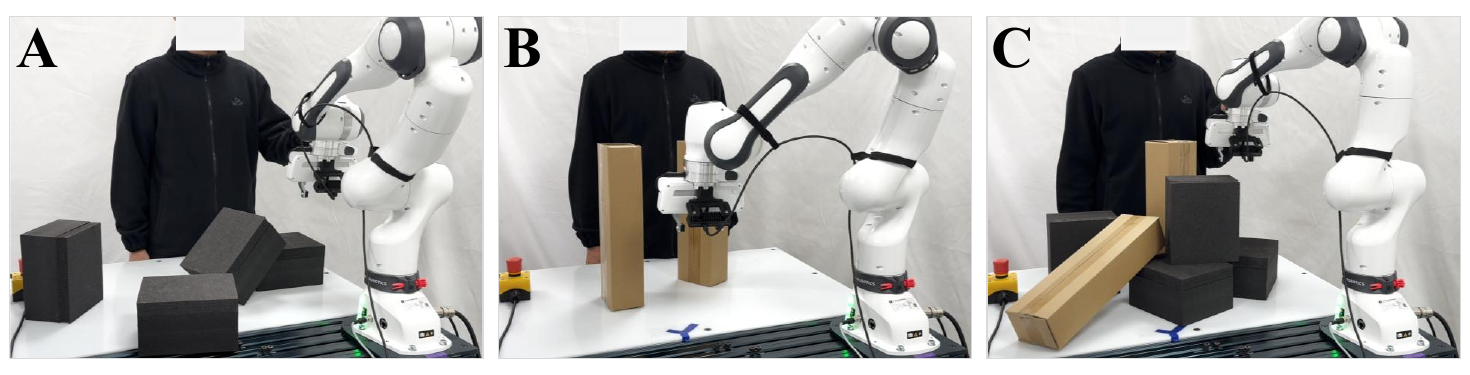}
  \caption{Representative obstacle layouts for the real-robot benchmark
    across scenarios A--C.}
  \Description{Three real-robot workspace photographs showing the obstacle
    layouts used in scenarios A, B, and C.}
  \label{fig:hardware-scenarios}
\end{figure}

\begin{table}[t]
  \centering
  \caption{Real-robot benchmark (\bestvalue{best}, \secondvalue{second best} per group).}
  \label{tab:hardware-benchmark}
  \begingroup
  \small
  \setlength{\tabcolsep}{1.2pt}
  \setlength{\aboverulesep}{0.28ex}
  \setlength{\belowrulesep}{0.28ex}
  \renewcommand{\arraystretch}{0.96}
  \newcommand{\coststat}[2]{#1\,\(\pm\)\,#2}
  \begin{tabular*}{\columnwidth}{@{\extracolsep{\fill}}clcccc}
    \toprule
    Group & Method & SR (\%) $\uparrow$ & MCD (s) $\downarrow$ &
      MCCT (s) $\downarrow$ & MNC $\downarrow$ \\
    \midrule
    \multirow{5}{*}{A} & IC & 33
      & \coststat{2.52}{0.93} & \coststat{10.69}{5.24} & \coststat{4.24}{1.97} \\
     & PITD & 60
      & \coststat{1.97}{0.74} & \hphantom{0}\coststat{4.83}{2.92} & \coststat{2.45}{1.21} \\
     & SMPC-A & 65
      & \coststat{1.42}{0.51} & \hphantom{0}\coststat{7.62}{3.75} & \coststat{5.37}{2.31} \\
     & CIAMP & \cellcolor{SecondFill}\secondvalue{73}
      & \cellcolor{SecondFill}\coststat{\secondvalue{1.06}}{0.36} & \cellcolor{SecondFill}\hphantom{0}\coststat{\secondvalue{2.32}}{1.40} & \cellcolor{SecondFill}\coststat{\secondvalue{2.19}}{1.10} \\
     & \textbf{UMBRA} & \cellcolor{BestFill}\bestvalue{92}
      & \cellcolor{BestFill}\coststat{\bestvalue{0.67}}{0.19} & \cellcolor{BestFill}\hphantom{0}\coststat{\bestvalue{1.17}}{0.74} & \cellcolor{BestFill}\coststat{\bestvalue{1.74}}{1.01} \\
    \midrule
    \multirow{5}{*}{B} & IC & 29
      & \coststat{2.43}{0.60} & \coststat{11.81}{5.29} & \coststat{4.86}{1.71} \\
     & PITD & 56
      & \coststat{2.06}{0.82} & \hphantom{0}\coststat{5.33}{3.24} & \coststat{2.59}{1.17} \\
     & SMPC-A & 72
      & \coststat{1.21}{0.44} & \hphantom{0}\coststat{6.32}{3.12} & \coststat{5.22}{2.21} \\
     & CIAMP & \cellcolor{SecondFill}\secondvalue{75}
      & \cellcolor{SecondFill}\coststat{\secondvalue{1.20}}{0.35} & \cellcolor{SecondFill}\hphantom{0}\coststat{\secondvalue{2.93}}{1.52} & \cellcolor{SecondFill}\coststat{\secondvalue{2.44}}{1.19} \\
     & \textbf{UMBRA} & \cellcolor{BestFill}\bestvalue{88}
      & \cellcolor{BestFill}\coststat{\bestvalue{0.74}}{0.27} & \cellcolor{BestFill}\hphantom{0}\coststat{\bestvalue{1.16}}{0.58} & \cellcolor{BestFill}\coststat{\bestvalue{1.57}}{0.69} \\
    \midrule
    \multirow{5}{*}{C} & IC & 31
      & \coststat{3.01}{1.09} & \coststat{12.82}{6.67} & \coststat{4.26}{2.13} \\
     & PITD & 51
      & \coststat{2.45}{0.74} & \hphantom{0}\coststat{6.68}{3.88} & \cellcolor{SecondFill}\coststat{\secondvalue{2.73}}{1.42} \\
     & SMPC-A & 59
      & \coststat{1.49}{0.40} & \hphantom{0}\coststat{9.70}{4.89} & \coststat{6.51}{2.62} \\
     & CIAMP & \cellcolor{SecondFill}\secondvalue{68}
      & \cellcolor{SecondFill}\coststat{\secondvalue{1.33}}{0.44} & \cellcolor{SecondFill}\hphantom{0}\coststat{\secondvalue{3.76}}{2.52} & \coststat{2.82}{1.63} \\
     & \textbf{UMBRA} & \cellcolor{BestFill}\bestvalue{89}
      & \cellcolor{BestFill}\coststat{\bestvalue{0.88}}{0.25} & \cellcolor{BestFill}\hphantom{0}\coststat{\bestvalue{1.71}}{1.05} & \cellcolor{BestFill}\coststat{\bestvalue{1.94}}{1.08} \\
    \midrule
    \multirow{5}{*}{\shortstack{All\\trials}}
     & IC & 31.0 & 2.76 & 12.18 & 4.41 \\
     & PITD & 55.7 & 2.21 & 5.30 & 2.40 \\
     & SMPC-A & 65.3 & 1.42 & 8.21 & 5.79 \\
     & CIAMP & \cellcolor{SecondFill}\secondvalue{72.0} & \cellcolor{SecondFill}\secondvalue{1.24} & \cellcolor{SecondFill}\secondvalue{2.95} & \cellcolor{SecondFill}\secondvalue{2.38} \\
     & \textbf{UMBRA} & \cellcolor{BestFill}\bestvalue{89.7} & \cellcolor{BestFill}\bestvalue{0.77} & \cellcolor{BestFill}\bestvalue{1.27} & \cellcolor{BestFill}\bestvalue{1.66} \\
    \bottomrule
  \end{tabular*}
  \endgroup
\end{table}

\begin{figure}[t]
  \centering
  \includegraphics[width=\columnwidth]{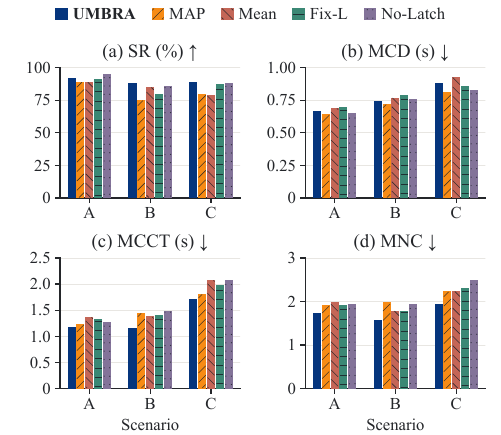}
  \caption{Component ablations in real-robot experiments across scenarios A--C:
    (a) success rate (SR), (b) mean contact duration (MCD), (c) mean
    cumulative contact time (MCCT), and (d) mean number of contacts
    (MNC).}
  \Description{Four grouped bar charts comparing UMBRA, MAP, Mean, Fix-L,
    and No-Latch across scenarios A--C in the real-robot experiments. The panels
    report success rate, mean contact duration, mean cumulative contact time, and
    mean number of contacts.}
  \label{fig:hardware-ablation}
\end{figure}

\subsubsection{Motion Redirection under Contact Budgets}
\label{sec:sim-benchmark}

We evaluate motion redirection under limited physical input in 32
tabletop layouts with varied obstacle geometry and placement. For each
layout, we generate 50 nominal paths, then relocate obstacles to create
collisions without changing the goals or regenerating the paths. Each
method is evaluated over 1,600 trials at each cumulative contact budget
$B\in\{0.5,1,2,3,5\}\,\mathrm{s}$. A trial succeeds if the robot reaches
the goal without collision and the total duration of corrective input
across interventions does not exceed $B$.

We compare UMBRA with impedance
control (\textbf{IC}), physically interactive trajectory deformations
(\textbf{PITD})~\cite{losey2018trajectory}, safe MPC alignment
(\textbf{SMPC-A})~\cite{xie2026safe}, and contact-informed adaptive motion planning
(\textbf{CIAMP})~\cite{song2026adaptive}. In simulation and on the real robot, PITD
receives force directly at its prescribed end-effector point, and IC pauses its
reference and uses gravity compensation during contact. After release, IC rejoins
the unedited reference. Each method is tuned on held-out pilot layouts and its
settings are fixed for evaluation.
A single scripted operator policy generates corrections for all methods. Only the
policy receives the relocated obstacle poses. At each predicted collision, it applies
a $2$--$30\,\mathrm{N}$ force along the minimum-distance direction from the obstacle
to the colliding path point, with a Gaussian perturbation to this direction. Force
magnitude and duration scale with the required deviation. The policy repeats the
correction while a conflict remains and contact budget is available. For UMBRA,
CIAMP, and IC, the policy samples the contact link uniformly from the reachable
links. SMPC-A receives the force direction, and time counts toward $B$ while this
feedback is active.

UMBRA achieves the highest success rate at every tested budget
(Fig.~\ref{fig:sim-budget-benchmark}). Its advantage is largest at
$0.5\,\mathrm{s}$, with 72.9\% success versus 55.8\% for the best baseline.
With a $1\,\mathrm{s}$ budget, UMBRA reaches 89.8\%, exceeding CIAMP's
88.2\% at $5\,\mathrm{s}$. Figure~\ref{fig:sim-scenes} shows the redirected
paths across all 32 layouts at $5\,\mathrm{s}$, where UMBRA succeeds
in 95.6\% of trials.

\begin{figure*}[t]
  \centering
  \includegraphics[width=\textwidth]{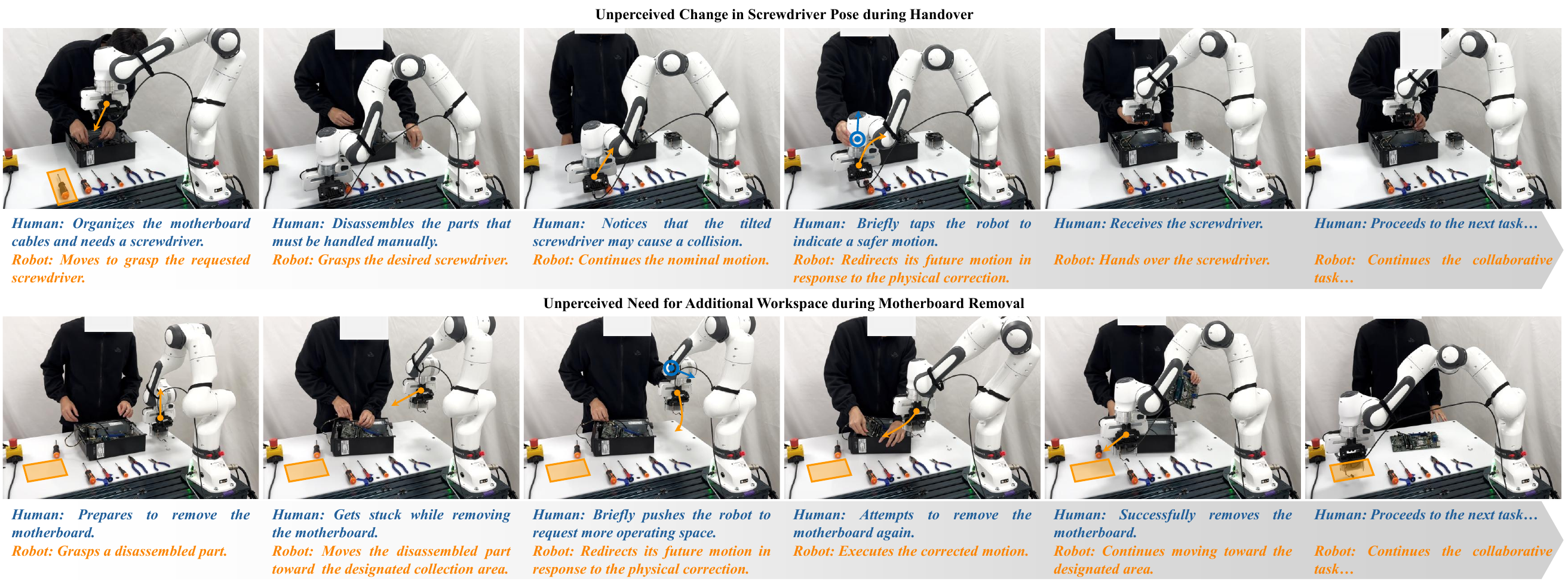}
  \caption{Collaborative disassembly demonstrations with brief physical
    corrections: redirected screwdriver handover after a pose change
    (top) and increased workspace for motherboard removal during part
    transport (bottom).}
  \Description{Two six-snapshot sequences show a person and a robot
    collaborating on desktop-computer disassembly. The upper sequence shows
    screwdriver pickup, a brief physical correction, motion redirection, and
    handover. The lower sequence shows part transport, a brief correction
    requesting additional operating space, redirected robot motion, and
    successful motherboard removal.}
  \label{fig:collaborative-disassembly}
\end{figure*}

\subsection{Real-Robot Experiments}
\label{sec:real-robot}

We evaluate UMBRA on a Franka Research 3, with physical corrections
applied by members of our research team.

\subsubsection{Body-Wide Contact Detection}
\label{sec:hardware-perception}

As the robot follows random trajectories, the operator applies 100
contacts per link (L1--L7) at random times. Without an independent
force reference, we assess whether UMBRA detects each contact.
UMBRA detects 685 of 700 events (97.9\%), with link-wise detection
rates of 96--100\% (Fig.~\ref{fig:hardware-perception}). Mean detected
contact duration from onset to release ranges from $0.69$ to
$0.78\,\mathrm{s}$ across links. We record $0.57$ false onsets per
minute of contact-free motion.

\subsubsection{Motion Redirection Benchmark}
\label{sec:hardware-benchmark}

We compare task success and physical intervention requirements
across three scenarios (Fig.~\ref{fig:hardware-scenarios}). Scenario A uses
four small boxes, B uses two elongated boxes, and C combines both
sets. We reposition obstacles during motion to create local conflicts
while preserving the task goal. Each method runs 100 trials per scenario
(10 layouts with 10 trajectories each). Any obstacle contact counts as
failure.
Method order is counterbalanced, and operators are instructed to resolve each
conflict with as few interventions as needed. For UMBRA, CIAMP, and IC, the
operator chooses a reachable link at each intervention. SMPC-A uses the
end-effector displacement induced by contact as directional feedback.
Success rate (SR) uses all trials. We average contact duration (MCD)
per event and cumulative contact time (MCCT) and contact count (MNC)
per path. Figure~\ref{fig:teaser} and Table~\ref{tab:hardware-benchmark} (A--C, mean $\pm$ SD) report costs for successful
paths. The last group includes failures ($n=300$ per method). UMBRA achieves success rates of 92\%, 88\%, and
89\% in A--C, exceeding CIAMP by 13--21 percentage points.
The scenario-stratified difference is 17.7 points (95\% CI,
11.5--23.8 points, $p=4\times10^{-8}$).
UMBRA has the lowest costs on successful paths in each scenario, averaging
$0.67$--$0.88\,\mathrm{s}$ per contact, $1.16$--$1.71\,\mathrm{s}$ of
contact per path, and 1.57--1.94 contacts per path.
Across all trials, MCCT is $1.27\,\mathrm{s}$ for UMBRA and
$2.95\,\mathrm{s}$ for CIAMP. On paths both methods completed, UMBRA
has lower MCD ($0.76$ vs.\ $1.21\,\mathrm{s}$), MCCT ($1.29$ vs.\
$2.95\,\mathrm{s}$), and MNC (1.70 vs.\ 2.44).
UMBRA averages $3.0\,\mathrm{ms}$ per update and $8.0\,\mathrm{s}$ per successful task.

\subsubsection{Component Ablations}
\label{sec:hardware-ablation}

We evaluated four ablations (Fig.~\ref{fig:hardware-ablation}) in the same
batch as the baselines, with the same layouts, trial counts, and metrics.
The UMBRA trials in Table~\ref{tab:hardware-benchmark} serve as the shared reference.
\textbf{MAP} uses the mean and covariance of the
maximum-probability contact site while retaining the site-conditioned filters.
\textbf{Mean} removes the covariance penalty in \eqref{eq:candidateqp}. \textbf{Fix-L}
uses a single fixed support length ($M=1$). \textbf{No-Latch} continues belief and
motion-edit updates through the unloading phase and commits the final candidate at
release. MAP and Mean reduce success rates, supporting the contributions
of contact-site marginalization and uncertainty-aware editing.
MAP, Mean, and Fix-L also increase cumulative contact time and
contact count per successful path in every scenario. UMBRA and
No-Latch each complete 269/300 trials, but No-Latch requires 21.2\%
more contacts on successful paths. Latching thus primarily reduces
repeated interventions and cumulative contact time.

\subsubsection{Collaborative Disassembly}
\label{sec:collaborative-disassembly}

In two desktop-computer disassembly tasks (Fig.~\ref{fig:collaborative-disassembly}), a collaborator
responds to changes the robot does not detect. During handover, the collaborator
notices that the tilted screwdriver could cause a collision and briefly
taps the robot's arm. UMBRA adjusts the approach so the robot can
complete the handover. In the second task, the collaborator needs
more room to remove the motherboard while the robot transports
a removed part. A brief push redirects the robot's path to provide clearance
without changing the part's destination. All 10 trials were completed
successfully.

\section{Conclusion}
\label{sec:conclusion}

UMBRA turns the robot body itself into a correction interface,
using joint-level proprioception to infer corrections from brief
physical contact. Uncertainty about contact location and force
shapes the resulting motion edit. UMBRA outperformed all four
baselines in task success at every simulated contact budget and
across all three real-robot scenarios, achieving
\mbox{88--92\%} success on the real robot. On successful real-robot
paths, it required fewer and shorter contacts, averaging
\mbox{$0.67$--$0.88\,\mathrm{s}$} per contact. Ablations confirmed
the benefits of contact-site marginalization and uncertainty-aware
editing. Collaborative disassembly demonstrated how brief physical
corrections can complement robot perception as task conditions
or a collaborator's needs change.

In real-robot trials with members of the research team, we measured
task success and quantified physical intervention by the number and
duration of contacts. A user study will complement these objective
measures with participants' ratings of perceived effort, comfort,
naturalness, and the predictability of the robot's response to
contact on different links. UMBRA's separation of correction
inference from motion editing provides a basis for adapting the
framework to different tasks. We plan to extend UMBRA to
whole-body motion redirection by using the inferred contact
location and its uncertainty to guide joint-space trajectory
edits. This would allow the robot to adapt its posture to
task-specific requirements, including creating additional
workspace for a collaborator while preserving the end-effector
path.

\begin{acks}
This work was partially supported by the
\grantsponsor{NSF}{U.S. National Science Foundation}{https://www.nsf.gov/}
(NSF) under Grant Nos.~\grantnum{NSF}{2422826} and \grantnum{NSF}{2527316}.
\end{acks}

\par\pagebreak[4]
\clearpage
\bibliographystyle{ACM-Reference-Format}
\makeatletter
\hyphenation{ProgPrompt}
\apptocmd{\@lbibitem}{\ifstrequal{#2}{singh2023progprompt}{\looseness=1\relax}{\looseness=0\relax}}{}{}
\makeatother
\bibliography{references}

@article{ajoudani2018progress,
  author  = {Arash Ajoudani and Andrea Maria Zanchettin and Serena Ivaldi and Alin Albu-Sch{\"a}ffer and Kazuhiro Kosuge and Oussama Khatib},
  title   = {Progress and Prospects of the Human--Robot Collaboration},
  journal = {Autonomous Robots},
  volume  = {42},
  number  = {5},
  pages   = {957--975},
  year    = {2018},
  doi     = {10.1007/s10514-017-9677-2}
}

@article{fan2024integrated,
  author  = {Junming Fan and Pai Zheng and Shufei Li and Lihui Wang},
  title   = {An Integrated Hand--Object Dense Pose Estimation Approach With Explicit Occlusion Awareness for Human--Robot Collaborative Disassembly},
  journal = {IEEE Transactions on Automation Science and Engineering},
  volume  = {21},
  number  = {1},
  pages   = {147--156},
  year    = {2024},
  doi     = {10.1109/TASE.2022.3215584}
}

@article{liu2023taskconstrained,
  author  = {Wansong Liu and Xiao Liang and Minghui Zheng},
  title   = {Task-Constrained Motion Planning Considering Uncertainty-Informed Human Motion Prediction for Human--Robot Collaborative Disassembly},
  journal = {IEEE/ASME Transactions on Mechatronics},
  volume  = {28},
  number  = {4},
  pages   = {2056--2063},
  year    = {2023},
  doi     = {10.1109/TMECH.2023.3275316}
}

@article{unhelkar2018humanaware,
  author  = {Vaibhav V. Unhelkar and Przemyslaw A. Lasota and Quirin Tyroller and Rares-Darius Buhai and Laurie Marceau and Barbara Deml and Julie A. Shah},
  title   = {Human-Aware Robotic Assistant for Collaborative Assembly: Integrating Human Motion Prediction With Planning in Time},
  journal = {IEEE Robotics and Automation Letters},
  volume  = {3},
  number  = {3},
  pages   = {2394--2401},
  year    = {2018},
  doi     = {10.1109/LRA.2018.2812906}
}

@inproceedings{unhelkar2014comparative,
  author    = {Vaibhav V. Unhelkar and Ho Chit Siu and Julie A. Shah},
  title     = {Comparative Performance of Human and Mobile Robotic Assistants in Collaborative Fetch-and-Deliver Tasks},
  booktitle = {Proceedings of the 2014 ACM/IEEE International Conference on Human-Robot Interaction},
  pages     = {82--89},
  publisher = {ACM},
  address   = {New York, NY, USA},
  year      = {2014},
  doi       = {10.1145/2559636.2559655}
}

@article{lasota2015analyzing,
  author  = {Przemyslaw A. Lasota and Julie A. Shah},
  title   = {Analyzing the Effects of Human-Aware Motion Planning on Close-Proximity Human--Robot Collaboration},
  journal = {Human Factors},
  volume  = {57},
  number  = {1},
  pages   = {21--33},
  year    = {2015},
  doi     = {10.1177/0018720814565188}
}

@inproceedings{ichter2023saycan,
  author    = {Brian Ichter and Anthony Brohan and Yevgen Chebotar and Chelsea Finn and Karol Hausman and Alexander Herzog and Daniel Ho and Julian Ibarz and Alex Irpan and Eric Jang and Ryan Julian and Dmitry Kalashnikov and Sergey Levine and Yao Lu and Carolina Parada and Kanishka Rao and Pierre Sermanet and Alexander T. Toshev and Vincent Vanhoucke and Fei Xia and Ted Xiao and Peng Xu and Mengyuan Yan and Noah Brown and Michael Ahn and Omar Cortes and Nicolas Sievers and Clayton Tan and Sichun Xu and Diego Reyes and Jarek Rettinghouse and Jornell Quiambao and Peter Pastor and Linda Luu and Kuang-Huei Lee and Yuheng Kuang and Sally Jesmonth and Nikhil J. Joshi and Kyle Jeffrey and Rosario Jauregui Ruano and Jasmine Hsu and Keerthana Gopalakrishnan and Byron David and Andy Zeng and Chuyuan Kelly Fu},
  title     = {Do As I Can, Not As I Say: Grounding Language in Robotic Affordances},
  booktitle = {Proceedings of the 6th Conference on Robot Learning},
  series    = {Proceedings of Machine Learning Research},
  volume    = {205},
  pages     = {287--318},
  publisher = {PMLR},
  address   = {Auckland, New Zealand},
  year      = {2023},
  url       = {https://proceedings.mlr.press/v205/ichter23a.html}
}

@inproceedings{singh2023progprompt,
  author    = {Ishika Singh and Valts Blukis and Arsalan Mousavian and Ankit Goyal and Danfei Xu and Jonathan Tremblay and Dieter Fox and Jesse Thomason and Animesh Garg},
  title     = {{ProgPrompt}: Generating Situated Robot Task Plans Using Large Language Models},
  booktitle = {Proceedings of the IEEE International Conference on Robotics and Automation},
  pages     = {11523--11530},
  publisher = {IEEE},
  address   = {Piscataway, NJ, USA},
  year      = {2023},
  doi       = {10.1109/ICRA48891.2023.10161317}
}

@inproceedings{cui2023right,
  author    = {Yuchen Cui and Siddharth Karamcheti and Raj Palleti and Nidhya Shivakumar and Percy Liang and Dorsa Sadigh},
  title     = {{``No, to the Right''}: Online Language Corrections for Robotic Manipulation via Shared Autonomy},
  booktitle = {Proceedings of the 2023 ACM/IEEE International Conference on Human-Robot Interaction},
  pages     = {93--101},
  publisher = {ACM},
  address   = {New York, NY, USA},
  year      = {2023},
  doi       = {10.1145/3568162.3578623}
}

@inproceedings{bucker2022reshaping,
  author    = {Arthur Bucker and Luis Figueredo and Sami Haddadin and Ashish Kapoor and Shuang Ma and Rogerio Bonatti},
  title     = {Reshaping Robot Trajectories Using Natural Language Commands: A Study of Multimodal Data Alignment Using Transformers},
  booktitle = {Proceedings of the IEEE/RSJ International Conference on Intelligent Robots and Systems},
  pages     = {978--984},
  publisher = {IEEE},
  address   = {Piscataway, NJ, USA},
  year      = {2022},
  doi       = {10.1109/IROS47612.2022.9981810}
}

@inproceedings{bucker2023latte,
  author    = {Arthur Bucker and Luis Figueredo and Sami Haddadin and Ashish Kapoor and Shuang Ma and Sai Vemprala and Rogerio Bonatti},
  title     = {{LATTE}: {LAnguage Trajectory TransformEr}},
  booktitle = {Proceedings of the IEEE International Conference on Robotics and Automation},
  pages     = {7287--7294},
  publisher = {IEEE},
  address   = {Piscataway, NJ, USA},
  year      = {2023},
  doi       = {10.1109/ICRA48891.2023.10161068}
}

@article{broad2017realtime,
  author  = {Alexander Broad and Jacob Arkin and Nathan D. Ratliff and Thomas M. Howard and Brenna D. Argall},
  title   = {Real-Time Natural Language Corrections for Assistive Robotic Manipulators},
  journal = {The International Journal of Robotics Research},
  volume  = {36},
  number  = {5--7},
  pages   = {684--698},
  year    = {2017},
  doi     = {10.1177/0278364917706418}
}

@article{tellex2020robots,
  author  = {Stefanie Tellex and Nakul Gopalan and Hadas Kress-Gazit and Cynthia Matuszek},
  title   = {Robots That Use Language},
  journal = {Annual Review of Control, Robotics, and Autonomous Systems},
  volume  = {3},
  pages   = {25--55},
  year    = {2020},
  doi     = {10.1146/annurev-control-101119-071628}
}

@article{paul2018efficient,
  author  = {Rohan Paul and Jacob Arkin and Derya Aksaray and Nicholas Roy and Thomas M. Howard},
  title   = {Efficient Grounding of Abstract Spatial Concepts for Natural Language Interaction with Robot Platforms},
  journal = {The International Journal of Robotics Research},
  volume  = {37},
  number  = {10},
  pages   = {1269--1299},
  year    = {2018},
  doi     = {10.1177/0278364918777627}
}

@article{kalinowska2023embodied,
  author  = {Aleksandra Kalinowska and Patrick M. Pilarski and Todd D. Murphey},
  title   = {Embodied Communication: How Robots and People Communicate Through Physical Interaction},
  journal = {Annual Review of Control, Robotics, and Autonomous Systems},
  volume  = {6},
  pages   = {205--232},
  year    = {2023},
  doi     = {10.1146/annurev-control-070122-102501}
}

@article{losey2018trajectory,
  author  = {Dylan P. Losey and Marcia K. O'Malley},
  title   = {Trajectory Deformations from Physical Human--Robot Interaction},
  journal = {IEEE Transactions on Robotics},
  volume  = {34},
  number  = {1},
  pages   = {126--138},
  year    = {2018},
  doi     = {10.1109/TRO.2017.2765335}
}

@article{hagenow2021corrective,
  author  = {Michael Hagenow and Emmanuel Senft and Robert Radwin and Michael Gleicher and Bilge Mutlu and Michael Zinn},
  title   = {Corrective Shared Autonomy for Addressing Task Variability},
  journal = {IEEE Robotics and Automation Letters},
  volume  = {6},
  number  = {2},
  pages   = {3720--3727},
  year    = {2021},
  doi     = {10.1109/LRA.2021.3064500}
}

@article{hogan1985impedance,
  author  = {Neville Hogan},
  title   = {Impedance Control: An Approach to Manipulation: Part {I}---Theory},
  journal = {Journal of Dynamic Systems, Measurement, and Control},
  volume  = {107},
  number  = {1},
  pages   = {1--7},
  year    = {1985},
  doi     = {10.1115/1.3140702}
}

@inproceedings{albu2003cartesian,
  author    = {Alin Albu-Sch{\"a}ffer and Christian Ott and Udo Frese and Gerd Hirzinger},
  title     = {{Cartesian} Impedance Control of Redundant Robots: Recent Results with the {DLR} Light-Weight Arms},
  booktitle = {Proceedings of the IEEE International Conference on Robotics and Automation},
  pages     = {3704--3709},
  publisher = {IEEE},
  address   = {Piscataway, NJ, USA},
  year      = {2003},
  doi       = {10.1109/ROBOT.2003.1242165}
}

@article{jarrasse2012framework,
  author  = {Nathana{\"e}l Jarrass{\'e} and Themistoklis Charalambous and Etienne Burdet},
  title   = {A Framework to Describe, Analyze and Generate Interactive Motor Behaviors},
  journal = {PLOS ONE},
  volume  = {7},
  number  = {11},
  pages   = {e49945},
  year    = {2012},
  doi     = {10.1371/journal.pone.0049945}
}

@article{mortl2012roles,
  author  = {Alexander M{\"o}rtl and Martin Lawitzky and Ayse Kucukyilmaz and Metin Sezgin and Cagatay Basdogan and Sandra Hirche},
  title   = {The Role of Roles: Physical Cooperation Between Humans and Robots},
  journal = {The International Journal of Robotics Research},
  volume  = {31},
  number  = {13},
  pages   = {1656--1674},
  year    = {2012},
  doi     = {10.1177/0278364912455366}
}

@article{losey2020correct,
  author    = {Dylan P. Losey and Marcia K. O'Malley},
  title     = {Learning the Correct Robot Trajectory in Real-Time from Physical Human Interactions},
  journal   = {ACM Transactions on Human-Robot Interaction},
  volume    = {9},
  number    = {1},
  articleno = {1},
  numpages  = {19},
  year      = {2019},
  doi       = {10.1145/3354139}
}

@inproceedings{bajcsy2017learning,
  author    = {Andrea Bajcsy and Dylan P. Losey and Marcia K. O'Malley and Anca D. Dragan},
  title     = {Learning Robot Objectives from Physical Human Interaction},
  booktitle = {Proceedings of the Conference on Robot Learning},
  series    = {Proceedings of Machine Learning Research},
  volume    = {78},
  pages     = {217--226},
  publisher = {PMLR},
  address   = {Mountain View, CA, USA},
  year      = {2017},
  url       = {https://proceedings.mlr.press/v78/bajcsy17a.html}
}

@article{losey2022physical,
  author  = {Dylan P. Losey and Andrea Bajcsy and Marcia K. O'Malley and Anca D. Dragan},
  title   = {Physical Interaction as Communication: Learning Robot Objectives Online from Human Corrections},
  journal = {The International Journal of Robotics Research},
  volume  = {41},
  number  = {1},
  pages   = {20--44},
  year    = {2022},
  doi     = {10.1177/02783649211050958}
}

@article{lee2011incremental,
  author  = {Dongheui Lee and Christian Ott},
  title   = {Incremental Kinesthetic Teaching of Motion Primitives Using the Motion Refinement Tube},
  journal = {Autonomous Robots},
  volume  = {31},
  number  = {2--3},
  pages   = {115--131},
  year    = {2011},
  doi     = {10.1007/s10514-011-9234-3}
}

@inproceedings{li2021learning,
  author    = {Mengxi Li and Alper Canberk and Dylan P. Losey and Dorsa Sadigh},
  title     = {Learning Human Objectives from Sequences of Physical Corrections},
  booktitle = {Proceedings of the IEEE International Conference on Robotics and Automation},
  pages     = {2877--2883},
  publisher = {IEEE},
  address   = {Piscataway, NJ, USA},
  year      = {2021},
  doi       = {10.1109/ICRA48506.2021.9560829}
}

@article{selvaggio2021autonomy,
  author  = {Mario Selvaggio and Marco Cognetti and Stefanos Nikolaidis and Serena Ivaldi and Bruno Siciliano},
  title   = {Autonomy in Physical Human--Robot Interaction: A Brief Survey},
  journal = {IEEE Robotics and Automation Letters},
  volume  = {6},
  number  = {4},
  pages   = {7989--7996},
  year    = {2021},
  doi     = {10.1109/LRA.2021.3100603}
}

@article{losey2018review,
  author  = {Dylan P. Losey and Craig G. McDonald and Edoardo Battaglia and Marcia K. O'Malley},
  title   = {A Review of Intent Detection, Arbitration, and Communication Aspects of Shared Control for Physical Human--Robot Interaction},
  journal = {Applied Mechanics Reviews},
  volume  = {70},
  number  = {1},
  pages   = {010804},
  year    = {2018},
  doi     = {10.1115/1.4039145}
}

@article{deSantis2008atlas,
  author  = {De Santis, Agostino and Bruno Siciliano and De Luca, Alessandro and Antonio Bicchi},
  title   = {An Atlas of Physical Human--Robot Interaction},
  journal = {Mechanism and Machine Theory},
  volume  = {43},
  number  = {3},
  pages   = {253--270},
  year    = {2008},
  doi     = {10.1016/j.mechmachtheory.2007.03.003}
}

@incollection{haddadin2016physical,
  author    = {Sami Haddadin and Elizabeth Croft},
  title     = {Physical Human--Robot Interaction},
  booktitle = {Springer Handbook of Robotics},
  editor    = {Bruno Siciliano and Oussama Khatib},
  edition   = {2},
  pages     = {1835--1874},
  publisher = {Springer},
  address   = {Cham, Switzerland},
  year      = {2016},
  doi       = {10.1007/978-3-319-32552-1_69}
}

@article{jin2023directional,
  author  = {Wanxin Jin and Todd D. Murphey and Zehui Lu and Shaoshuai Mou},
  title   = {Learning From Human Directional Corrections},
  journal = {IEEE Transactions on Robotics},
  volume  = {39},
  number  = {1},
  pages   = {625--644},
  year    = {2023},
  doi     = {10.1109/TRO.2022.3190221}
}

@inproceedings{bajcsy2018feature,
  author    = {Andrea Bajcsy and Dylan P. Losey and Marcia K. O'Malley and Anca D. Dragan},
  title     = {Learning from Physical Human Corrections, One Feature at a Time},
  booktitle = {Proceedings of the 2018 ACM/IEEE International Conference on Human-Robot Interaction},
  pages     = {141--149},
  publisher = {ACM},
  address   = {New York, NY, USA},
  year      = {2018},
  doi       = {10.1145/3171221.3171267}
}

@article{mehta2024unified,
  author    = {Shaunak A. Mehta and Dylan P. Losey},
  title     = {Unified Learning from Demonstrations, Corrections, and Preferences during Physical Human--Robot Interaction},
  journal   = {ACM Transactions on Human-Robot Interaction},
  volume    = {13},
  number    = {3},
  articleno = {39},
  numpages  = {25},
  year      = {2024},
  doi       = {10.1145/3623384}
}

@article{xie2026safe,
  author  = {Zhixian Xie and Wenlong Zhang and Yi Ren and Zhaoran Wang and George J. Pappas and Wanxin Jin},
  title   = {Safe {MPC} Alignment with Human Directional Feedback},
  journal = {IEEE Transactions on Robotics},
  volume  = {42},
  pages   = {750--769},
  year    = {2026},
  doi     = {10.1109/TRO.2026.3651678}
}

@inproceedings{bobu2021featureexpansive,
  author    = {Andreea Bobu and Marius Wiggert and Claire J. Tomlin and Anca D. Dragan},
  title     = {Feature Expansive Reward Learning: Rethinking Human Input},
  booktitle = {Proceedings of the 2021 ACM/IEEE International Conference on Human-Robot Interaction},
  pages     = {216--224},
  publisher = {ACM},
  address   = {New York, NY, USA},
  year      = {2021},
  doi       = {10.1145/3434073.3444667}
}

@inproceedings{losey2018uncertainty,
  author    = {Dylan P. Losey and Marcia K. O'Malley},
  title     = {Including Uncertainty when Learning from Human Corrections},
  booktitle = {Proceedings of the 2nd Conference on Robot Learning},
  series    = {Proceedings of Machine Learning Research},
  volume    = {87},
  pages     = {123--132},
  publisher = {PMLR},
  address   = {Z{\"u}rich, Switzerland},
  year      = {2018},
  url       = {https://proceedings.mlr.press/v87/losey18a.html}
}

@inproceedings{bobu2018misspecified,
  author    = {Andreea Bobu and Andrea Bajcsy and Jaime F. Fisac and Anca D. Dragan},
  title     = {Learning under Misspecified Objective Spaces},
  booktitle = {Proceedings of the 2nd Conference on Robot Learning},
  series    = {Proceedings of Machine Learning Research},
  volume    = {87},
  pages     = {796--805},
  publisher = {PMLR},
  address   = {Z{\"u}rich, Switzerland},
  year      = {2018},
  url       = {https://proceedings.mlr.press/v87/bobu18a.html}
}

@article{bobu2020misspecification,
  author  = {Andreea Bobu and Andrea Bajcsy and Jaime F. Fisac and Sampada Deglurkar and Anca D. Dragan},
  title   = {Quantifying Hypothesis Space Misspecification in Learning from Human--Robot Demonstrations and Physical Corrections},
  journal = {IEEE Transactions on Robotics},
  volume  = {36},
  number  = {3},
  pages   = {835--854},
  year    = {2020},
  doi     = {10.1109/TRO.2020.2971415}
}

@article{haddadin2017collisions,
  author  = {Sami Haddadin and De Luca, Alessandro and Alin Albu-Sch{\"a}ffer},
  title   = {Robot Collisions: A Survey on Detection, Isolation, and Identification},
  journal = {IEEE Transactions on Robotics},
  volume  = {33},
  number  = {6},
  pages   = {1292--1312},
  year    = {2017},
  doi     = {10.1109/TRO.2017.2723903}
}

@inproceedings{manuelli2016localizing,
  author    = {Lucas Manuelli and Russ Tedrake},
  title     = {Localizing External Contact Using Proprioceptive Sensors: The Contact Particle Filter},
  booktitle = {Proceedings of the IEEE/RSJ International Conference on Intelligent Robots and Systems},
  pages     = {5062--5069},
  publisher = {IEEE},
  address   = {Piscataway, NJ, USA},
  year      = {2016},
  doi       = {10.1109/IROS.2016.7759743}
}

@inproceedings{golz2015contact,
  author    = {Saskia Golz and Christian Osendorfer and Sami Haddadin},
  title     = {Using Tactile Sensation for Learning Contact Knowledge: Discriminate Collision from Physical Interaction},
  booktitle = {Proceedings of the IEEE International Conference on Robotics and Automation},
  pages     = {3788--3794},
  publisher = {IEEE},
  address   = {Piscataway, NJ, USA},
  year      = {2015},
  doi       = {10.1109/ICRA.2015.7139726}
}

@article{blom1988imm,
  author  = {Henk A. P. Blom and Yaakov Bar-Shalom},
  title   = {The Interacting Multiple Model Algorithm for Systems with Markovian Switching Coefficients},
  journal = {IEEE Transactions on Automatic Control},
  volume  = {33},
  number  = {8},
  pages   = {780--783},
  year    = {1988},
  doi     = {10.1109/9.1299}
}

@article{farouki2012bernstein,
  author  = {Rida T. Farouki},
  title   = {The {Bernstein} Polynomial Basis: A Centennial Retrospective},
  journal = {Computer Aided Geometric Design},
  volume  = {29},
  number  = {6},
  pages   = {379--419},
  year    = {2012},
  doi     = {10.1016/j.cagd.2012.03.001}
}

@inproceedings{song2026adaptive,
  author    = {Jiurun Song and Xiao Liang and Minghui Zheng},
  title     = {Adaptive Motion Planning via Contact-Based Intent Inference for Human--Robot Collaboration},
  booktitle = {Proceedings of the 2026 American Control Conference},
  publisher = {IEEE},
  address   = {Piscataway, NJ, USA},
  year      = {2026},
  pages     = {268--275},
  url       = {https://ieeexplore.ieee.org/document/11615994}
}

\end{document}